\documentclass[a4paper, 10 pt, conference]{ieeeconf}  % Comment this line out if you need a4paper

\IEEEoverridecommandlockouts                              % This command is only needed if 
\usepackage{cite}
\usepackage{amsmath,amssymb}
\usepackage{graphicx}
\usepackage[caption=false,font=footnotesize]{subfig}
\usepackage{booktabs,array}
\usepackage{microtype}
\usepackage{etoolbox}
\usepackage[hidelinks]{hyperref}
\usepackage{xcolor}
\usepackage{tabularx}
\usepackage{amsmath, amssymb}

\title{\LARGE \bf
Who Decides What a Care Robot Does? Healthcare Professionals' Perspectives on Delegating Care to Robots in Aging in Place
}

\author{Neil Fernandes$^{1}$, Thomas M. Kwok$^{1}$, Hisham Khalil$^{1}$, Ellie Luo$^{1}$, Siméon Capy$^{2}$, Eiichi Yoshida$^{3}$, Yue Hu$^{1}$% <-this % stops a space
\thanks{This work has been submitted to the IEEE for possible publication.
Copyright may be transferred without notice, after which this version may
no longer be accessible.}
\thanks{We acknowledge the support of the Natural Sciences and Engineering
Research Council of Canada (NSERC) CREATE ADVENTOR program,
funding reference number 584985, and the National Research Council of
Canada (NRC), Canada-Japan 3+2 collaborative funding reference number
AiP-302-1}
\thanks{$^{1}$Department of Mechanical and Mechatronics Engineering, University of Waterloo, Waterloo, Canada; Email: {\tt\small \{neil.fernandes, thomasm.kwok, hisham.khalil, ellie.luo, yue.hu\}@uwaterloo.ca}}
\thanks{$^{2}$Kawada Technologies, Inc., 111-0036 Taito, Japan; Email: {\tt\small simeon.capy@kawada.co.jp}}
\thanks{$^{3}$Department of Medical and Robotic Engineering Design, Faculty of Advanced Engineering, Tokyo University of Science, 125-8585 Katsushika, Japan; Email: {\tt\small eiichi.yoshida@rs.tus.ac.jp}}
}

\begin{document}

\maketitle
 \thispagestyle{empty}
\pagestyle{empty}

%%%%%%%%%%%%%%%%%%%%%%%%%%%%%%%%%%%%%%%%%%%%%%%%%%%%%%%%%%%%%%%%%%%%%%%%%%%%%%%%
\begin{abstract}
Using robots to support aging in place raises questions about which care tasks to delegate and who should control the robot during patient assistance. This paper examines these questions through perspectives from robotics research and industry. We also report findings from an exploratory questionnaire involving 22 healthcare professionals who work with older adults. Participants were more comfortable with robotic assistance when direct patient interaction was absent and expressed reservations about fully autonomous assistance in patient-facing care. They preferred a semi-autonomous robot that could pursue operator-defined goals while retaining human oversight. Drawing on these findings, we discuss broader questions surrounding autonomy and caregiving delegation in the development and deployment of care robots, and propose future directions for making the conditions of delegation explicit.

\end{abstract}
% \begin{IEEEkeywords}
% Robot Companions and Social Robots, Narrative and Story-telling in Interaction, Child-Robot Interaction
% \end{IEEEkeywords}

%%%%%%%%%%%%%%%%%%%%%%%%%%%%%%%%%%%%%%%%%%%%%%%%%%%%%%%%%%%%%%%%%%%%%%%%%%%%%%%%

\section{Introduction}
\label{sec:introduction}

% Population aging is reshaping healthcare and long-term care systems worldwide. Aging in place (AiP), defined as remaining in one's home and community while maintaining independence and social connections~\cite{wiles2012aging}, is increasingly preferred by older adults and promoted through public policies in different countries. Because most older adults continue to reside in private dwellings rather than institutional settings~\cite{fpt2025housing}, supporting people in their homes and communities has become an increasingly important societal challenge. This challenge is amplified by continued population aging. In Japan, adults aged 65 years or older constituted 29.5\% of the population in 2026, up from 21.5\% in 2007~\cite{hasegawa2026superaged,japan2026population}. Canada is experiencing a similar demographic shift, with older adults accounting for 20.0\% of the population in 2026~\cite{statcan2026age}.

Population aging is reshaping healthcare and long-term care systems worldwide. Aging in place (AiP), defined as remaining in one's home and community while maintaining independence and social connections~\cite{wiles2012aging}, is widely preferred by older adults and is gaining policy importance in many countries \cite{oecd2025healthyageing}. Because most older adults continue to reside in private dwellings rather than institutional settings~\cite{fpt2025housing}, supporting people in their homes and communities has become an increasingly important societal challenge. This challenge is amplified by continued population aging. In Japan, adults aged 65 years or older constituted 29.5\% of the population in 2026, up from 21.5\% in 2007~\cite{hasegawa2026superaged,japan2026population}. Canada is experiencing a similar demographic shift, with older adults accounting for 20.0\% of the population in 2026~\cite{statcan2026age}.

Meeting the growing demand for AiP requires both a sufficient care workforce and adequate time to provide individualized support. However, many healthcare systems are facing increasing workforce and resource pressures. In Japan, the Ministry of Health, Labour and Welfare projects a 26.5\% increase in the long-term care workforce requirement between 2022 and 2040, from 2.15 to 2.72 million workers~\cite{mhlw2024careworkforce}. In a Canadian health authority, home care nurses reported that documentation requirements and pressure to complete more visits reduced the time available for caring and building relationships with patients and their families~\cite{sanders2026homecare}. These challenges have motivated growing interest in technologies that support older adults while helping healthcare professionals manage increasing demands on care services.

Robotic technologies are increasingly being explored as a means of supporting older adults AiP. Healthcare robotics research has investigated robots for a wide range of caregiving activities, including medication management \cite{wilson2018sorting}, physical assistance such as feeding \cite{park2020feeding}, and social companionship through robotic pets \cite{hudson2020robotic}. These developments suggest that robots could play diverse roles within future care ecosystems. However, determining whether a robot can perform a task is only part of the challenge. The adoption of care robots depends on whether healthcare professionals are willing to use them in practice. As key decision-makers in care settings, healthcare professionals influence which technologies are implemented, how they are used, and the roles they are permitted to play in patient care. Existing evidence suggests that acceptance varies across care activities. For example, Finnish home care workers were more willing to accept robotic assistance for medication-related tasks than for washing, dressing, and toileting \cite{rantanen2018adoption}. Despite growing interest in care robotics, limited work has examined healthcare professionals' perspectives on using robots to support older adults AiP. Recognizing the importance of these perspectives in shaping the integration of robots into care practices, we examine how healthcare professionals view the potential role of robots in this context. We use these perspectives to reflect on broader questions regarding autonomy, responsibility, and the future of care robotics. To that end, this paper makes the following contributions:
\begin{enumerate}
    \item We provide perspectives emerging from both robotics research and commercial development.
    \item We report exploratory perspectives from healthcare professionals regarding robot-supported AiP, including preferred levels of autonomy and the perceived suitability of robots for different care activities.
    \item We provide recommendations for future research and deployment of care robots that consider not only technical capability but also stakeholder expectations and societal impact.
\end{enumerate}
\section{Perspectives from Robotics Research}
\label{sec:research}

\subsection{Physical assistive robots for older adults AiP}

Physical assistance spans object manipulation and activities involving direct bodily contact. For example, Park et~al.\ \cite{park2020feeding} developed a PR2-based feeding system with user-commanded subtasks and autonomous food acquisition and delivery, evaluating its use with people both with and without motor impairments. Erickson et~al.\ \cite{erickson2018dressing} investigated robot-assisted dressing using force prediction and model predictive control to reduce risks associated with physical contact during dressing. These studies illustrate how robotics research is expanding beyond object manipulation toward care activities that involve close interaction with the body. They also show that physical caregiving introduces safety, supervision, and human oversight requirements that are less prominent in conventional manipulation tasks.

% Physical assistance spans object manipulation and activities involving bodily contact. For example, Park et~al.\ \cite{park2020feeding} developed a PR2-based feeding system with user-commanded subtasks and autonomous food acquisition and delivery, evaluated on people with and without motor impairments. Erikson et~al.\ \cite{erickson2018dressing} evaluated hospital gown robot-assisted dressing on 10 participants, combining force sensing and control designed to handle specific risks. Such works focused on either a specific population (e.g., people with disabilities) or a specific task at a time, limiting generalization to diverse conditions.

Robots for cognitive assistance support participation in everyday activities, generally without requiring direct physical contact. For example, Wang et~al.\ \cite{wang2017activities} studied ten dyads of older adults with Alzheimer's disease and family healthcare professionals following interactions with a teleoperated robot that prompted handwashing and tea preparation. Olatunji et~al.\ \cite{olatunji2025support} involved twelve older adults with varying abilities in a home simulation using the Stretch mobile manipulator. These studies illustrate how robots may support older adults through guidance, prompting, and activity completion rather than through direct physical assistance alone. They raise broader questions about how such support should be personalized, supervised, and incorporated into everyday care.

% Cognitive assistance can support participation in an activity. Wang et~al.\ \cite{wang2017activities} studied ten dyads of older adults with Alzheimer's disease and family caregivers after interacting with a teleoperated robot that prompted handwashing and tea preparation. The study elicited views on support and relationships, but autonomous performance in occupied homes was not evaluated. Olatunji et~al.\ \cite{olatunji2025support} similarly involved twelve older adults with varying abilities in a home simulation with Stretch. These procedures inform design considerations while leaving sustained autonomous use for subsequent evaluation.

\subsection{Social Assistive Robots for older adults AiP}

Socially assistive robots have been investigated for companionship, cognitive training, and social interaction \cite{lin2022engagement, abdi2018scoping}. Unlike physical assistance, the value of social assistance is not in completing a task, but in supporting wellbeing, engagement, and participation. For example, Hudson et~al.\ \cite{hudson2020robotic} interviewed 20 older adults using robotic pets. Participants described cuddling, grooming, sleeping with, and introducing the robots to others, suggesting that robots can become incorporated into everyday routines and social lives. 

However, responses to social robots are highly individual. After eight weeks of interaction with PARO, Chen et~al.\ \cite{chen2022paro} identified experiences ranging from comfort and social connection to distancing oneself from the robot. Similarly, Frennert and \"Ostlund \cite{frennert2014concerns} cautioned against assuming that older adults would need or desire robotic companionship. These findings suggest that the perceived value of a social robot depends not only on its appearance or capabilities, but also on the role an individual wishes it to play.

Social value may also arise from supporting human relationships rather than replacing them. Rheman et~al.\ \cite{rheman2024telepresence} documented conversations and shared activities during a seven-month deployment in seven older adults' homes, illustrating how robots can facilitate connections among people. These studies highlight that social assistance can serve different purposes, including companionship, engagement, and maintaining interpersonal relationships. Consequently, outcomes such as comfort, participation, and clinical benefit should be evaluated separately rather than treated as interchangeable indicators of success.

\begin{figure*}[!t]
    \centering
    \subfloat[\label{fig:robot_features}]{%
        \includegraphics[width=0.48\textwidth]{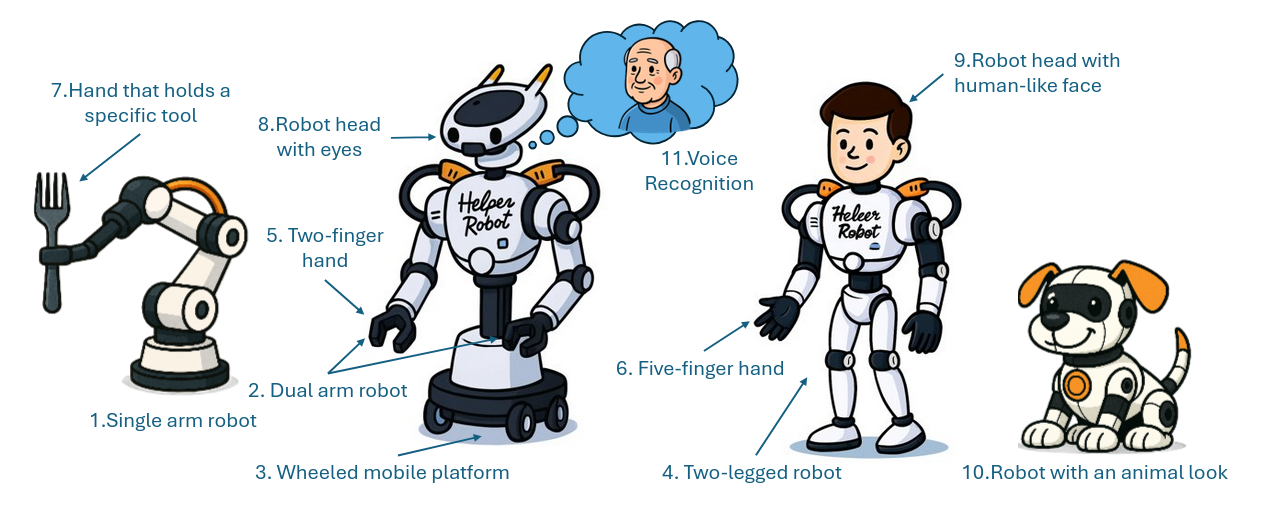}}
    \hfill
    \subfloat[\label{fig:autonomy_levels}]{%
        \includegraphics[width=0.48\textwidth]{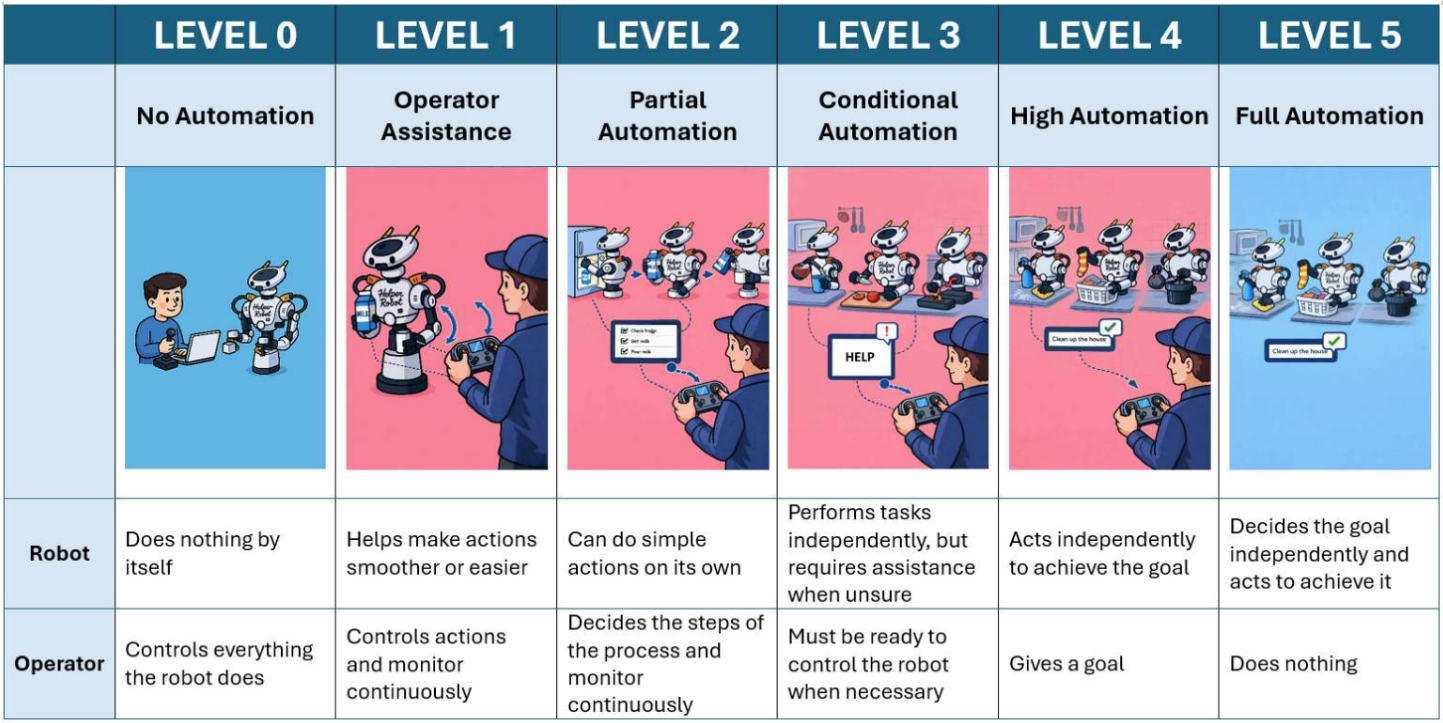}}
    \caption{(a) Illustration to aid in rating preferred features on robots for assisting older adults AiP (participants could multiple choices). (b) Illustration depciting levels of autonomy for a robot, from 1 (no automation) to 5 (fully autonomous).}
    \label{fig:features_autonomy}
    \vspace{-4mm}
\end{figure*}

\section{Perspectives from the Robotics Industry}
\label{sec:industry}

Market data and product announcements suggest that commercial investment
in home robotics remains concentrated on household chores rather than on
care, and that manufacturers' near-term ambitions lie in extending
chore-oriented products rather than in moving into personal assistance.
In the International Federation of Robotics (IFR) supplier sample for 2024,
97\% of consumer robots sold were for household chores. Suppliers reported
selling 536 care-at-home robots, primarily to assist with mobility
and object handling \cite{ifr2025service}. In 2025, robot vacuums accounted
for 24.1 million of the 32.7 million home cleaning and lawn-care robots
tracked by International Data Corporation (IDC). IDC expects advances
in artificial intelligence (AI) and integration with other home devices to
drive further growth in this market \cite{zhao2026cleaning}.

Companies such as Figure are developing humanoid robots to assist
with a range of household tasks \cite{figure2025figure03}.
The IFR, however, describes the broader market for humanoid robots as still in an
early stage of commercialization \cite[p.~15]{ifr2026service}.
When 1X opened pre-orders for its NEO humanoid in October 2025, it
priced early-access units at US\$20,000 with delivery in 2026 and
announced a US\$499 monthly subscription \cite{humanoidreport2026neo}. Owners
can assign chores and schedule a remote operator from 1X to guide the
robot through an unfamiliar task \cite{onex2026neo}, an arrangement that
makes explicit who supports the robot when its autonomy is
insufficient. Moreover, 1X's description of NEO does
not indicate whether the robot or its remote operators are intended to
assist with hands-on personal care such as feeding or dressing
\cite{onex2026neo}, leaving open whether at home care forms part of the market
these companies envision.

Where industry outlooks address care, they treat AiP as a
long-term source of demand, yet current offerings for older adults
remain either narrowly scoped or delivered through institutional
channels. The IFR expects population aging and healthcare staffing shortages to drive demand for medical robots, including in rehabilitation and older
adult care \cite[p.~14]{ifr2026service}. Across service robotics, it
expects advances in AI to support growth and flexible payment models to
ease upfront costs \cite[p.~15]{ifr2026service}. For home use especcially, companies like Intuition
Robotics sought to distribute its ElliQ companion through aging agencies
and healthcare organizations \cite{skuler2023elliq}, enrolling 834
older adults through a state-funded program in New York
\cite{intuition2026nysofa}.

\section{Perspectives from the Caregiving Community}
\label{sec:caregiving}

Castonguay and Hegg-Deloye \cite{castonguay2026priorities} surveyed 235 self-selected nursing staff and students across healthcare settings. Cleaning and supply delivery received high priority, while mental health monitoring and injections or specimen collection received lower priority \cite{castonguay2026priorities}. Most participants reported no workplace robot, so these findings concern anticipated acceptability. Institutional implementation also introduces the orientation, time-use, and service-process issues in work discussed in Section~\ref{sec:industry} \cite{melkas2020impacts,wong2024adoption,koh2021barriers}. Building on these findings, further work is needed to understand the conditions under which healthcare providers working with older adults would welcome robotic assistance. Our exploratory questionnaire contributes to this discussion by eliciting these professionals' willingness to use different robot control modes in scenarios with and without direct interaction with older adults, alongside their assessments of suitability for specific care activities.

\section{Exploratory Questionnaire}
We designed an exploratory questionnaire to examine healthcare professionals' perspectives on potential roles for robotic assistance in supporting older adults. Specifically, the questionnaire explored how caregiving responsibilities might be delegated between humans and robots, examining attitudes toward robot autonomy, human oversight, patient-facing interactions, and potential caregiving applications. We recruited healthcare professionals working with older adults through local care homes in [REDACTED]; eligible participants were adults who work, or had prior professional experience, in a healthcare or caregiving role. The questionnaire was anonymous, completed online in about 15 minutes, and allowed participants to skip any question. 

Participants first reported their workplace type, job title, years of experience, age range, and gender identity (see Table \ref{tab:participants}). They then answered open-ended questions about tasks they considered repetitive, annoying, or lacking added value, as well as tasks they are proud of and enjoy. These questions were included to explore which aspects of caregiving healthcare professionals might be willing to delegate to robotic systems and which they viewed as central to their professional role. Each question was asked twice: once for activities involving direct patient interaction and once for activities without patient interaction (due to insufficient number of responses, we were not able to perform any meaningful analyses). Patient interaction was defined for participants as direct physical interaction with a person, such as touching a patient. This allowed us to examine whether direct patient contact influenced attitudes toward robotic assistance. Participants then viewed an illustration of robot features and selected all that they would find helpful (See Fig. \ref{fig:robot_features}). Participants also reported whether they had used or seen a robot at work (regularly, occasionally, or never) and, if so, in what context, through an open-ended response. 

To introduce the control modes, we showed an illustration of both a remote-controlled and an autonomous robot. Participants rated their willingness to use remote-controlled, autonomous, and hybrid-controlled robots, with and without patient interaction, from 1 (not at all) to 5 (absolutely). They then viewed a chart of six autonomy levels, from Level 0 (no automation) to Level 5 (full automation), describing the robot's and operator's roles, and chose the level a hybrid-controlled robot should have (Fig.~\ref{fig:autonomy_levels}). This was done to investigate the division of labor and responsibility between the robot and operator in hybrid-controlled mode. Three additional items assessed participants' comfort with new technologies, fear of being replaced by a robot, and perceptions of whether robots could help with time-consuming and repetitive tasks, each from not at all to absolutely. These measures were included to provide context for participants' views on robot autonomy, as attitudes toward autonomous systems may be influenced by familiarity with technology, concerns about workforce displacement, and perceived usefulness.

Participants then judged how suitable a robot would be for 5 care activities, from bad to good: helping a patient get dressed, preparing pill boxes, preparing food, feeding a patient, and talking to and emotionally supporting patients. These activities were selected to represent a range of caregiving responsibilities involving different levels of physical contact and social or emotional engagement. Their selection was informed by prior discussions with our Expert by Experience (EBE) Advisors and healthcare professionals during questionnaire development, as well as common themes in the care robotics literature \cite{erickson2018dressing, wilson2018sorting, olatunji2025support, park2020feeding, hudson2020robotic}. After each rating, they could explain their answer in their own words, and a final open question asked which other tasks a robot could perform. 

\begin{figure*}[!t]
    \centering
    \subfloat[\label{fig:willingness}]{%
        \includegraphics[width=0.47\textwidth]{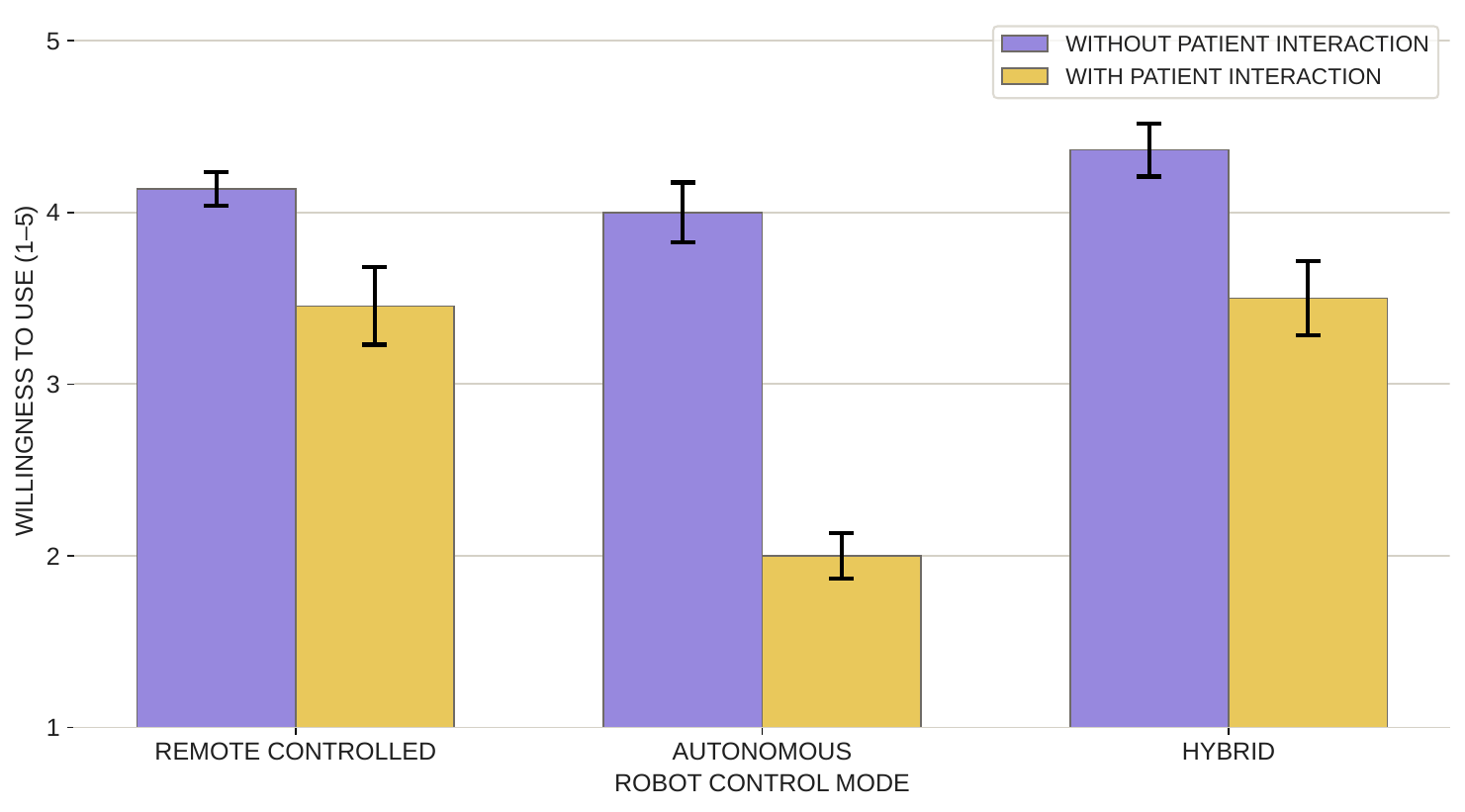}}
    \hfill
    \subfloat[\label{fig:autonomy}]{%
        \includegraphics[width=0.47\textwidth]{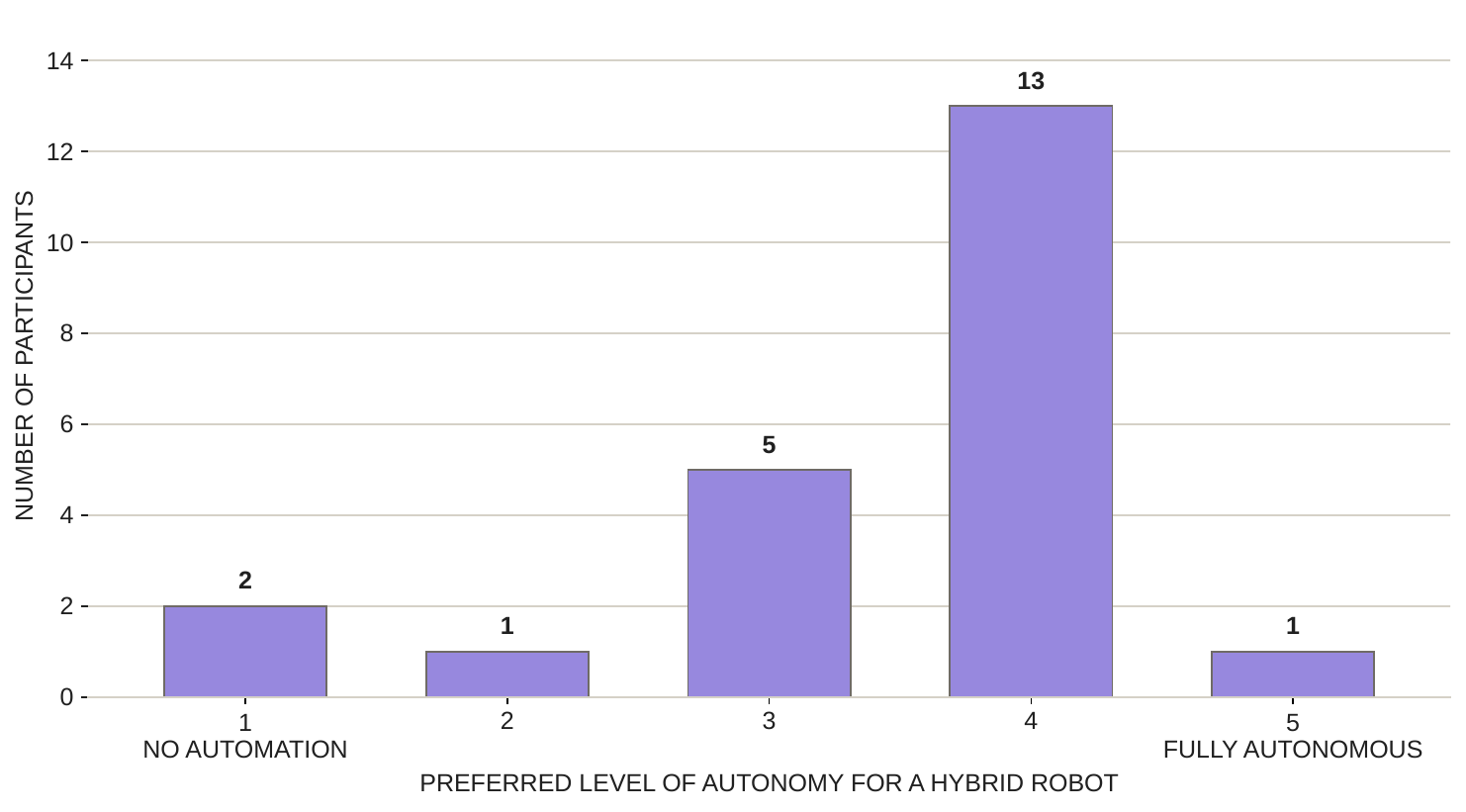}}
    \caption{Control and autonomy preferences ($N=22$). (a) Mean willingness to use each robot control mode with and without patient interaction, from 1 (not at all) to 5 (absolutely); error bars show standard errors of the mean. (b) Preferred levels of autonomy.}
    \label{fig:control}
    \vspace{-4mm}
\end{figure*}
\section{Results from the Questionnaire}

\subsection{Participant Demographics}
% Addition A: participant table.
% Added a more compact version (we can remove this and go to the old one if we have enough space)
\begin{table}[t]
\caption{Participant characteristics ($N=22$); counts in parentheses}
\label{tab:participants}
\centering
\footnotesize
\setlength{\tabcolsep}{4pt}
\renewcommand{\arraystretch}{1.25}
\begin{tabularx}{\columnwidth}{@{}lX@{}}
\toprule
Characteristic & Category ($n$) \\
\midrule
Role           & Nurse (9), Social Worker (6), Manager (5), Doctor (1), Health Educator (1) \\
Workplace      & General Hospital (9), Medical Center (6), Long-term Care Center (3), Other or Community (4) \\
Experience     & $\geq$10 years (15), $<$10 years (7) \\
Robots at work & Seen or used occasionally (13), Regularly (2), Never (7) \\
Age            & 30 to 50 years (18), Under 30 or over 50 (4) \\
Gender         & Woman (13), Man (6), Non-binary (2), Undisclosed (1) \\
\bottomrule
\end{tabularx}
\end{table}

The questionnaire received 22 responses (Table~\ref{tab:participants}). Most participants were nurses (9) or social workers (6), and 15 had at least 10 years of experience. Moreover, 15 participants had seen or used robots at work, although none described the context of that exposure or the type of robots.

This research involving human participants was reviewed and received ethics clearance through a University Board, and all participants provided informed consent to participate in the study and to use anonymized quotations from their open-ended responses. Given the limited sample size, we restrict our analysis to descriptive reporting. We summarize response distributions and preserve the paired structure of the ordinal ratings \cite{svensson2001guidelines}. 

% Because every respondent evaluated each robot in both scenarios, we report for each comparison the number of participants who assigned a higher, equal, or lower rating to one condition than to the other. These comparisons describe patterns within the sample and do not infer any population-level effects.

\subsection{Patient Interaction and Preferred Autonomy}

% POSSIBILITY FO HUMAN INTERVENTION IS THE EFFECT SEEN IN THE RESULTS

Results show that willingness to use each control mode was lower when the robot was described as interacting directly with a patient (Fig. \ref{fig:willingness}), referring to direct physical interaction between the robot and the patient. The largest difference was observed for autonomous operation, for which the mean decreased from 4 without patient interaction to 2 with patient interaction. The corresponding means decreased from 4.14 to 3.45 for remote control and from 4.36 to 3.50 for hybrid control. 

Regarding preference for robot autonomy (Fig. \ref{fig:autonomy}), 13 participants preferred level 4 autonomy, meaning they preferred high automation in which the robot acts independently to achieve the goal, with the operator giving the robot a goal. 5 participants selected level 3, and 2 selected level 1, along with 1 participant rating that the robots should be at level 5. These ratings suggest that many participants were open to a high degree of robot autonomy while favoring human oversight during direct physical care. A robot could accommodate both preferences by carrying out an operator-defined goal while allowing the operator to intervene during physical contact with an older adult. 
% Related work on shared autonomy illustrates how users can retain control over the assistance they receive. For example, Gopinath et~al.~\cite{gopinath2017shared} allowed users of an assistive robotic arm to adjust how much the robot contributed to their movements.
\begin{figure*}[t]
    \centering
    \subfloat[\label{fig:taskratings}]{%
        \includegraphics[width=0.48\textwidth]{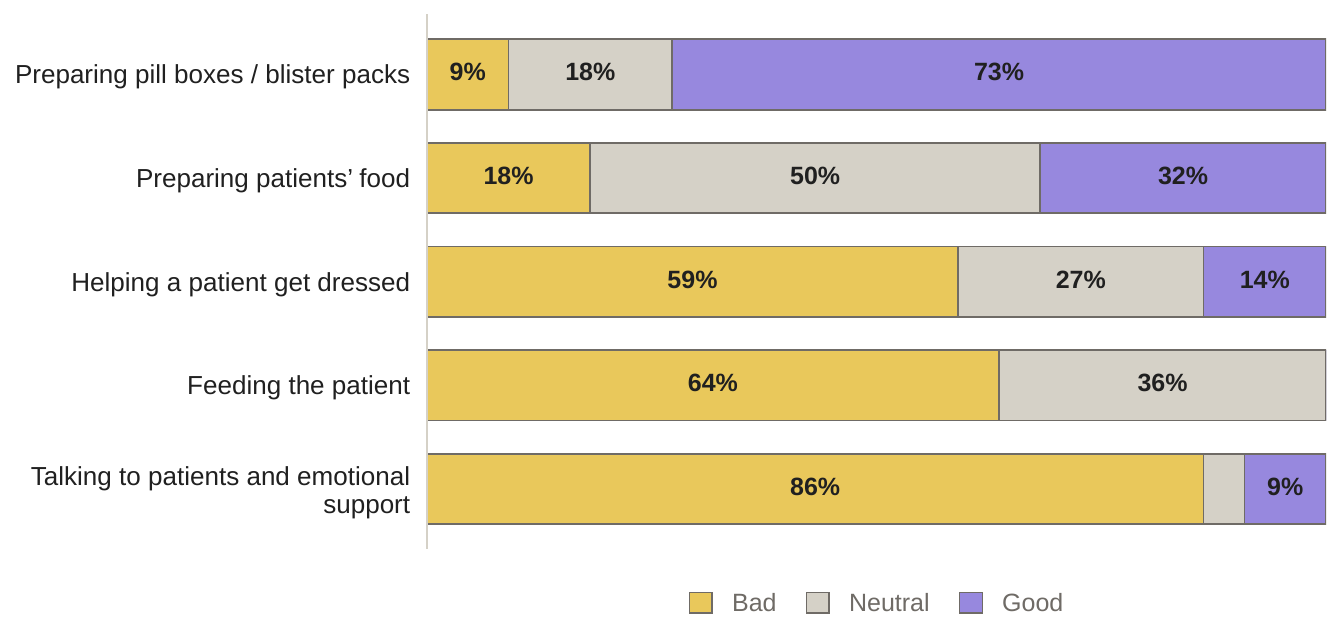}}
    \hfill
    \subfloat[\label{fig:autonomy}]{%
        \includegraphics[width=0.48\textwidth]{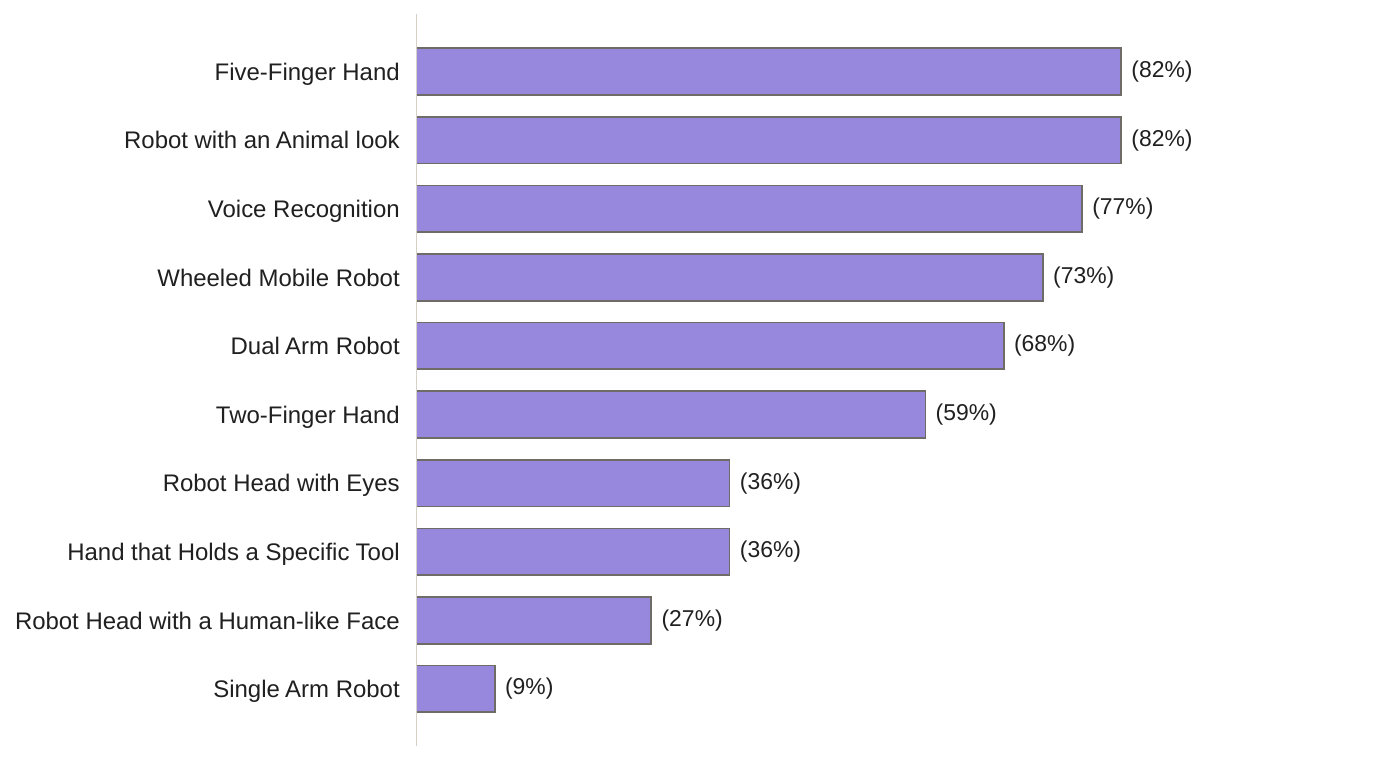}}
    \caption{Task suitability and desired robot features ($N=22$). (a) Perceived suitability of 5 patient-care activities. Grouped bars show the percentage selecting 1 (bad), 2 (the middle category), or 3 (good); labels show rounded percentages. (b) Robot features selected as helpful (multiple selections allowed).}
    \label{fig:tasks}
    \vspace{-4mm}
\end{figure*}

\subsection{Task Suitability and Its Justifications}
Preparing pill boxes or blister packs received 72.7\% of \textit{good} ratings, making it the most rated task out
of the 5 activities (Fig.~\ref{fig:taskratings}). P17
and P22 both wrote, ``robots are good at sorting''. For food preparation, 32\% participants selected \textit{good}. As one participant explained: ``Meal preparation could be handled by a robot if they were
programmed to diet specifications ...'' (P4). The most common rating was
\textit{neutral} (11 of 22, 50\%). Another participant described food preparation as: ``... hit or
miss since the robot should be trained in keeping in mind patient preferences  ...'' (P5). Of the 18\% who selected
\textit{bad}, one explained: ``... [robots] can make mistakes which would lead to patient getting sick'' (P22). Helping a patient get dressed received 59\% \textit{bad} ratings, as noted by a participant who explained, ``The robot would need to be able to recognize pain and other stimuli that the patient would give'' (P4). Feeding a patient received 64\%
\textit{bad} ratings 64\%. The remaining 36\% participants rated
feeding \textit{neutral}. One participant mentioned: ``the robot would need the
precise movements to feed patients'' (P12). Talking to patients and providing emotional support received the most
\textit{bad} ratings (86\%), with one participant even saying ``robot [do] not have emotional intelligence'' (P22). However, of the 2 participants (9\%) who rated this activity \textit{good}, one saw value in conversation for people living alone, writing: ``Some patients living in the community by themselves are very lonely. Having a conversation with them would help!'' (P4).

These results suggest that suitability followed the kind of reservation a task raised. Participants were most accepting of \textit{bounded} operations on objects, such as sorting medication, and least accepting of tasks involving direct physical contact (dressing, feeding) or a relationship with the patient (emotional support). Concerns about dressing and feeding concerned safety and what a robot would need to be able to do, whereas those about emotional support concerned what a robot is, namely that it lacks empathy. Emotional support requires no touch yet was rated lowest of all, so physical contact alone does not explain the ratings.

\subsection{Design Expectations and Professional Roles}
A five-finger hand and an animal-like appearance were the features most often selected as helpful for supporting AiP, each chosen by 81.8\% participants (Fig.~\ref{fig:autonomy}). Also, 77.3\% of 
participants selected voice recognition, 72.7\% selected wheeled
mobility and 68.2\% selected two arms. A human-like face was selected by 27.3\% of participants. Participants could select multiple features
and chose a median of five. Finally, 86\% of participants rated talking with patients and
providing emotional support as a \emph{bad} use of a robot
(Fig.~\ref{fig:taskratings}).  

These results may suggest that one possibility for older adults who are aging in
place is that an animal-like robot could offer opportunities for social
interaction while helping with a practical task. Marchetti et~al.\  \cite{marchetti2022pet}
observed an example in a care home, where some residents with dementia
played with a cat-like robot while recognizing its function as a floor
cleaner. A related design can be seen in
Miroki, which combines animal-like ears (to provide a positive and joyful interaction)
with arms designed to grasp and carry objects
\cite{vallee2024designing,enchantedtoolsmirokai}. Given the favorable
ratings for pill-box preparation, a next step is to ask
older adults whether they would welcome an animal-like robot that
helps with this task.

\section{Directions for Research and Deployment}
\label{sec:directions}

% NEW SUBSECTION
\subsection{Specify Who Is Involved and When}

Participants separated autonomous operation from the two human-involved modes, but not those modes from each other, and most preferred a highly automated robot with minimal human supervision. One reading is that participants value an accountable person in the activity more than a particular division of control. Future studies should specify who that person is: the caregiver at the bedside, a colleague elsewhere in the facility, or a remote operator employed by a provider, as in NEO's scheduled remote assistance \cite{humanoidreport2026neo}. These arrangements differ in familiarity, accountability, and access to the home or ward, and may not be equally acceptable. Because willingness depended on patient interaction more than on control mode alone, autonomy may also be allocated by situation. A robot could act autonomously when transporting supplies and require supervision when approaching or touching a person, consistent with treating autonomy as a property of the task and environment \cite{beer2014autonomy}. Therefore. future evaluations should examine how the robot recognizes that a person is involved, how it requests supervision, and what happens when none is available.

% NEW SUBSECTION
% \subsection{Start from the Work Caregivers Want to Hand Over}

% The few participants who described their own work named documentation and information gathering as low-value tasks, and patient outcomes and direct care as sources of pride. The activities rated least suitable for robots (dressing, feeding, and emotional support) belong to the second group. If this pattern holds in larger samples, candidate roles should begin with named burdens such as logistics, medication preparation and delivery, and room readiness, some of which may call for software more than for a robot. Expectations about form deserve the same attention. Most participants selected dual arms and five-finger hands, while two selected single-arm designs, including the wheelchair-mounted arm and the mobile manipulator \cite{atigossou2025social,olatunji2025support}. Whether such expectations reflect task requirements or familiar images of robots should be examined with concrete systems.

\subsection{Recognize Individual and Changing Preferences}

Interest in household help, companionship, and human contact can coexist. Design should allow people to choose activities and interaction styles, including declining a proposed role. The contrast between comforting and distancing experiences with PARO \cite{chen2022paro} reinforces the value of offering choices. Familiarization should also allow time to learn controls, judge usefulness, and revise an initial impression. Other healthcare professionals may bring different technology experience, but greater exposure alone cannot establish future acceptance. Hauk et al.'s meta-analysis of 144 studies \cite{hauk2018silver} linked age differences in technology acceptance to perceived ease of use and technology type, with effects not explained solely by cohort change. Longitudinal work should examine how changing abilities, needs, experience, and available support shape acceptance. 

Our responses align with this caution: participants who had seen robots at work were more often willing to use them away from patients, yet less often willing to use remote- or hybrid-controlled robots with patients than participants without that exposure. This suggests that familiarity may sharpen the distinction between settings instead of raising acceptance. Importantly, acceptance of robots in non-patient-facing roles did not necessarily extend to patient-facing care. Future studies should therefore evaluate these contexts separately and present concrete robot embodiments through images, videos, or demonstrations, as perceptions may vary depending on the system being considered.

% Our responses align with this caution: participants who had seen robots at work were more often willing to use them away from patients, yet less often willing to use remote- or hybrid-controlled robots with patients, than participants without that exposure. Familiarity may sharpen the distinction between settings instead of raising acceptance. Willingness away from patients also gave little indication of willingness with them, so experience from deployments without patient contact should be carried over to patient-facing use with care. Studies should present concrete embodiments through images, video, or demonstration, and report which was used.

\subsection{Plan for Attachment and Continuing Relationships}

A robot can become emotionally significant through repeated everyday interaction. This creates responsibilities during maintenance, replacement, and withdrawal. In a pilot with 13 older adults, Yamazaki et al.\ \cite{yamazaki2023absence} documented continuing attachment and distress following the robot's removal, with variation in adjustment. These findings motivate discussion of continuity and the end of access before deployment. Our questionnaire highlights a related consideration: participants frequently selected animal appearance as a helpful robot feature while rating emotional support as an unsuitable role for robots. Thus, a design that encourages attachment may be chosen even when users do not view the robot as a source of emotional support. Evaluations should examine relationships with the robot and changes in human contact, including whether it facilitates shared activities \cite{rheman2024telepresence,sharkey2012granny}.

\section{Conclusion}

Aligning robotics with AiP requires understanding not only what robots can do, but also what roles people are willing to entrust to them. In our exploratory questionnaire, healthcare professionals' willingness to use robots depended on whether a robot interacted directly with patients and whether a person remained involved in the activity. Participants preferred shared autonomy over autonomous operation for patient-facing care, viewed routine tasks as more suitable for robotic assistance than emotionally sensitive ones, and expressed concerns about delegating aspects of caregiving that require human judgment and understanding. Together with findings from the research and commercial communities, these perspectives suggest that future work should make the division of labor explicit and examine how robotic assistance affects interpersonal relationships and quality of life over time.

% \IEEEtriggeratref{15}
\bibliographystyle{IEEEtran}
\bibliography{citations_abbreviated}

\end{document}